\documentclass[10pt,letterpaper]{article}
\usepackage{microtype,graphicx,tikz,subcaption,booktabs,multirow}
\usepackage{hyperref}
\usepackage{times,fancyhdr,xcolor,algorithm,algorithmic,natbib}
\usepackage{amsmath,amssymb,mathtools,amsthm,pifont,xurl,stfloats}
\usepackage[capitalize,noabbrev]{cleveref}

\usepackage{amsmath,amsfonts,bm}

\def\eqref#1{equation~\ref{#1}}
\def\Eqref#1{Equation~\ref{#1}}

\def\1{\bm{1}}

\DeclareMathAlphabet{\mathsfit}{\encodingdefault}{\sfdefault}{m}{sl}
\SetMathAlphabet{\mathsfit}{bold}{\encodingdefault}{\sfdefault}{bx}{n}

\newcommand{\papertitle}{BFPS: A Bidirectional Folded Prefix Scan Context Parallelism for Linear Attention}
\definecolor{linkblue}{rgb}{0,0.08,0.45}
\hypersetup{
  colorlinks=true,allcolors=linkblue,pdfpagemode=UseNone,
  pdftitle={\papertitle},
  pdfauthor={Ruiyu Qiu, Weiqiang Wu, Peng Guo, Zhi Li, Jiangben Wang},
  pdfsubject={Context parallelism for linear attention},
  pdfkeywords={BFPS, prefix scan, context parallelism, linear attention}
}
\newcommand{\cmark}{\ding{51}}
\newcommand{\xmark}{\ding{55}}
\providecommand{\theHalgorithm}{\arabic{algorithm}}
\newcommand{\doi}[1]{\href{https://doi.org/#1}{doi: #1}}
\setcitestyle{authoryear,round,citesep={;},aysep={,},yysep={;}}

\twocolumn
\renewcommand{\footnoterule}{\kern-3pt\hrule width .8in\kern2.6pt}
\makeatletter
\renewcommand{\@listi}{\leftmargin\leftmargini}
\renewcommand{\small}{\@setfontsize\small{9pt}{10pt}}
\renewcommand{\footnotesize}{\@setfontsize\footnotesize{9pt}{10pt}}
\renewcommand{\scriptsize}{\@setfontsize\scriptsize{7pt}{8pt}}
\renewcommand{\tiny}{\@setfontsize\tiny{6pt}{7pt}}
\renewcommand{\large}{\@setfontsize\large{12pt}{14pt}}
\renewcommand{\Large}{\@setfontsize\Large{14.4pt}{16pt}}
\renewcommand{\@seccntformat}[1]{\csname the#1\endcsname.~}
\renewcommand{\section}{\@startsection{section}{1}{0pt}{-.12in}{.02in}{\large\bfseries\raggedright}}
\renewcommand{\subsection}{\@startsection{subsection}{2}{0pt}{-.10in}{.01in}{\normalsize\bfseries\raggedright}}
\renewcommand{\paragraph}{\@startsection{paragraph}{4}{0pt}{1.5ex plus .5ex minus .2ex}{-1em}{\normalsize\bfseries}}
\makeatother
\renewenvironment{abstract}
  {\centerline{\large\bfseries Abstract}\vspace{-.12in}\begin{quote}}
  {\par\end{quote}\vskip .12in}
\newcommand{\paperauthor}[1]{\mbox{\bfseries #1}\,\textsuperscript{1\,}\space}
\AddToHook{env/algorithmic/begin}{\setlength{\algorithmicindent}{1em}}
\begin{document}
\twocolumn[{
  \thispagestyle{plain}
  \begin{center}
    \baselineskip=18pt
    \hrule height1pt \vskip .25in
    {\Large\bfseries\papertitle}
    \vskip .22in \hrule height1pt \vskip .3in
  \end{center}
  \begingroup
    \setlength{\topsep}{0pt}
    \setlength{\parskip}{0pt}
    \begin{center}
      \paperauthor{Ruiyu Qiu} \paperauthor{Weiqiang Wu} \paperauthor{Peng Guo}
      \paperauthor{Zhi Li} \paperauthor{Jiangben Wang}
    \end{center}
  \endgroup
  \vskip .3in
}]
\makeatletter
{\let\@footnotetext\H@@footnotetext\let\thefootnote\relax
 \footnotetext{\hspace*{-\footnotesep}\textsuperscript{1}Huawei Technologies Co. Ltd.\\
   Correspondence to: Weiqiang Wu.\vspace{17pt}}}
\makeatother

\begin{abstract}
  Context parallelism (CP) scales linear attention to long contexts, and hybrid models adopt zigzag partitioning to balance causal attention workloads.
  However, recovering boundary states across non-contiguous chunks under non-diagonal transitions remains challenging, incurring high communication and storage costs.
  In this paper, we propose Bidirectional Folded Prefix Scan (BFPS), an efficient three-stage CP strategy supporting zigzag partitioning and non-diagonal transitions.
  First, adjacent devices exchange affine summaries to fold chunks into contiguous two-chunk intervals.
  Second, odd and even device domains concurrently run prefix scans over their sequence halves.
  Third, BFPS distributes the prefixes in one round for boundary-state recovery.
  This design achieves logarithmic communication depth and per-device transfer volume with constant temporary storage, while overlapping computation and communication via head-group pipelining.
  On 256 Ascend 950DT NPUs, BFPS accelerates Kimi Delta Attention (KDA) by $2.36\times$ over KCP at a sequence length of $16\text{K}$ per NPU. For a 1B hybrid model with a sequence length of $1\text{K}$ per NPU, BFPS improves end-to-end training throughput by $49.7\%$ while keeping the temporary memory required for the KDA scan nearly constant as the CP size increases.
\end{abstract}

\section{Introduction}
\label{sec:introduction}

Long-context capabilities enable large language models (LLMs) to integrate information across long documents and code~\citep{bai2025longbenchv2,deepseek2026v4,geminiteam2024gemini15,cao2026qwen3coder}. Training on such long sequences makes computation and memory in high demand. Standard attention has quadratic computational complexity ($\mathcal{O}(L^2)$) with respect to sequence length $L$~\citep{vaswani2017attention,dao2022flashattention}, and longer sequences require more memory for training activations~\citep{korthikanti2023reducing}. These costs constrain the context length and training throughput attainable with a given hardware budget.

\begin{figure}[t]
    \centering
    \includegraphics[width=\columnwidth]{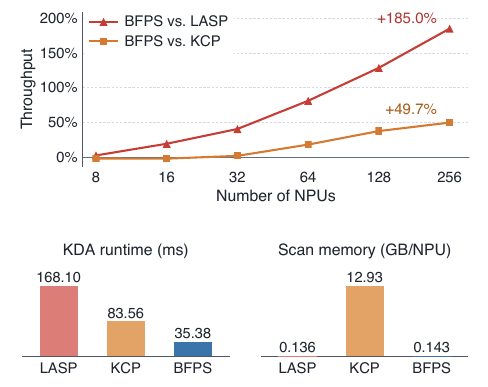}
    \caption{End-to-end training throughput gains of BFPS over LASP and KCP on a 1B hybrid model with a sequence length of $1\text{K}$ per NPU (top). The lower panels show the combined forward and backward runtime of KDA (left) and peak temporary memory for the KDA scan (right) on 256 Ascend 950DT NPUs at sequence lengths of $16\text{K}$ and $1\text{K}$ per NPU, respectively.}
    \label{fig:result}
\end{figure}

Linear attention reduces this computational cost by aggregating past information into a fixed-size recurrent state, lowering the computational complexity to $\mathcal{O}(Ld^2)$ with hidden dimension $d$~\citep{katharopoulos2020transformers}. Recent variants, including Gated Linear Attention (GLA), DeltaNet, Gated DeltaNet (GDN), and Kimi Delta Attention (KDA), focus on how the recurrent state is retained and updated~\citep{yang2024gla,schlag2021linear,yang2025gateddelta,kimi2025linear}. The update is an affine transformation of the previous state plus a local token contribution, where variants such as GDN and KDA apply a non-diagonal transition matrix that couples rows of the state.

To train on longer sequences, context parallelism (CP) distributes token-level computation and activations across $P$ devices~\citep{sun2025lasp}, where each local segment requires an incoming boundary state summarizing all preceding tokens. Zigzag partitioning, which splits the sequence into $2P$ chunks and pairs an early chunk with a late chunk on each rank, was proposed to replace contiguous partitioning for workload balance~\citep{grattafiori2024llama,yang2025context}. However, since the two chunks on each rank do not have contiguous positions in the sequence, each rank must summarize different prefix to recover the two separate boundary states.

Existing CP strategies struggle to recover these boundary states efficiently under zigzag partitioning and non-diagonal transitions. Sequential state passing forwards the recurrent state along the logical sequence~\citep{sun2025lasp}, forming a serial chain of $\mathcal{O}(P)$ dependent communication steps. AllGather-based methods break this serial dependency by collecting local summaries across all ranks before local prefix reconstruction~\citep{ma2026composable}. For example, LASP-2~\citep{sun2025lasp2} sums local state contributions for additive transitions, while KCP~\citep{kimi2026k3} and its zigzag implementation in Flash Linear Attention (FLA-CP)~\citep{yang2024fla} gather cumulative transition matrices and local state contributions, which are referred to as affine summaries, to handle non-diagonal updates. However, gathering all segment summaries incurs $\mathcal{O}(PD)$ communication volume and $\mathcal{O}(PD)$ temporary buffer storage per rank, where $D$ denotes the per-segment summary size. Besides, dimension-partitioned pipelining in ZeCO~\citep{chou2025zeco} reduces per-rank communication to $\mathcal{O}(D)$ via All-Scan along the key dimension, but relies on diagonal decay and cannot be directly applied when non-diagonal transitions couple state rows. Consequently, scalable CP for general linear attention requires a cross-rank prefix scan that simultaneously supports non-diagonal transitions and zigzag partitioning while achieving higher efficiency on both communication and storage.

In this paper, we propose \textbf{Bidirectional Folded Prefix Scan (BFPS)}, a CP strategy for linear attention with zigzag partitioning. BFPS first exchanges summaries between adjacent ranks, which enables two chunks to form a logically contiguous interval. Then, odd and even ranks scan the first and second halves of the sequence in parallel, using recursive doubling~\citep{kogge1973parallel} and preserving the logical order of composition. A final exchange distributes the prefixes needed to recover both local boundary states. Throughout the scan, ranks exchange only affine summaries, while token data remain on their original ranks. BFPS requires $\mathcal{O}(\log P)$ communication rounds without gathering all summaries on every rank. To overlap computation and communication, we interleave summary generation, composition, and communication across two independent head groups. State recovery and local output kernels continue to process all heads together.

As shown in Figure~\ref{fig:result}, the throughput advantage of BFPS over LASP and KCP grows with the CP size. On 256 Ascend 950DT NPUs, BFPS improves end-to-end training throughput by $185.0\%$ over LASP and $49.7\%$ over KCP on a 1B hybrid model. Meanwhile, the temporary memory required per NPU for the KDA scan remains nearly constant as the CP size increases.

Our main contributions are as follows:
\begin{itemize}
    \item We introduce BFPS, a CP strategy for linear attention that preserves the load balance of zigzag partitioning and combines ordered summary scans with head-group pipelining to overlap computation and communication.
    \item We prove that BFPS achieves logarithmic communication depth and a logarithmic number of summary exchanges per rank, and can be executed with a constant number of summaries per rank.
    \item We implement BFPS for the forward and backward of KDA and evaluate the efficiency and scalability on up to 256 Ascend 950DT NPUs.
\end{itemize}

\section{Related Works}
\label{sec:related_works}
In this section, we first review linear attention and its chunk-wise parallel formulation using KDA as a representative model. We then review context parallelism for full attention, including zigzag partitioning for load balancing under causal masking. Finally, we discuss existing context parallelism methods for linear attention.

\subsection{Linear Attention}
\label{sec:linear_attention}
Linear attention aggregates past key-value information into a recurrent state, which has fixed size, with computation that scales linearly with sequence length for a fixed number of heads and fixed head dimensions~\citep{katharopoulos2020transformers}. GLA proposes state updates with data-dependent decay, DeltaNet uses delta-rule updates, and GDN and KDA combine both mechanisms~\citep{yang2024gla,yang2024deltanet,yang2025gateddelta,kimi2025linear}.

In KDA, for a single attention head, the token-level state update is given by
\begin{equation}
\begin{aligned}
    \mathbf{S}_t & = \mathbf{M}_t \mathbf{S}_{t-1} + \beta_t \mathbf{k}_t \mathbf{v}_t^\top, \\
    \mathbf{M}_t & := \big(\mathbf{I} - \beta_t \mathbf{k}_t \mathbf{k}_t^\top\big)\operatorname{Diag}(\boldsymbol{\alpha}_t),
\end{aligned}
    \label{eq:affine_state_update}
\end{equation}
where $t$ is the token index, $\mathbf{S}_t\in\mathbb{R}^{d_k\times d_v}$ is the recurrent state, $\mathbf{M}_t\in\mathbb{R}^{d_k\times d_k}$ is the transition matrix, $\mathbf{k}_t\in\mathbb{R}^{d_k}$ and $\mathbf{v}_t\in\mathbb{R}^{d_v}$ are the key and value vectors, $\boldsymbol{\alpha}_t\in[0,1)^{d_k}$ is the channel-wise decay gate, and $\beta_t\in[0,1]$ controls the delta-rule write strength.

\begin{table*}[!b]
    \centering
    \caption{Comparison of context parallelism methods for linear attention. $P$ denotes the CP size and $D$ denotes the per-head state or summary size.}
    \label{tab:cp_comparison}
    \small
    \begin{tabular}{lccccc}
        \toprule
        Method & Comm. rounds & Comm. / rank & Temp. storage / rank & Non-diagonal & Zigzag \\
        \midrule
        LASP         & $\mathcal{O}(P)$      & $\mathcal{O}(D)$        & $\mathcal{O}(D)$      & \cmark & \xmark \\
        LASP-2       & $\mathcal{O}(1)$      & $\mathcal{O}(PD)$       & $\mathcal{O}(PD)$     & \xmark & \xmark \\
        ZeCO         & $\mathcal{O}(P)$      & $\mathcal{O}(D)$        & $\mathcal{O}(D)$      & \xmark & \xmark \\
        KCP / FLA-CP & $\mathcal{O}(1)$      & $\mathcal{O}(PD)$       & $\mathcal{O}(PD)$     & \cmark & \cmark \\
        \textbf{BFPS (Ours)}             & $\mathcal{O}(\log P)$ & $\mathcal{O}(D\log P)$  & $\mathcal{O}(D)$      & \cmark & \cmark \\
        \bottomrule
    \end{tabular}
\end{table*}

The token-level recurrence in \Eqref{eq:affine_state_update} is inefficient for training as it cannot fully utilize hardware matrix multiplication units. To enable parallel training, the chunk-wise form divides the sequence into contiguous chunks of length $C$~\citep{sun2023retentive,yang2024deltanet,kimi2025linear}. Let $\mathbf{S}_{[i]} := \mathbf{S}_{iC}$ denote the state after the $i$-th chunk. Unrolling \Eqref{eq:affine_state_update} over chunk $i$ gives the chunk-level state update
\begin{equation}
    \mathbf{S}_{[i]} = \underbrace{\mathbf{M}_{[i]} \mathbf{S}_{[i-1]}}_{\text{inter-chunk}} + \underbrace{\mathbf{B}_{[i]}}_{\text{intra-chunk}},
    \label{eq:chunkwise_recurrence}
\end{equation}
where $\mathbf{S}_{[i-1]}, \mathbf{S}_{[i]} \in \mathbb{R}^{d_k\times d_v}$ are the incoming and outgoing states of chunk $i$, $\mathbf{M}_{[i]} = \prod_{t=iC}^{(i-1)C+1} \mathbf{M}_t \in \mathbb{R}^{d_k\times d_k}$ is the cumulative transition matrix across chunk $i$, and $\mathbf{B}_{[i]} \in \mathbb{R}^{d_k\times d_v}$ is the local state contribution accumulated within chunk $i$ starting from $\mathbf{S}_{[i-1]}=\mathbf{0}$. Both $\mathbf{M}_{[i]}$ and $\mathbf{B}_{[i]}$, along with the intra-chunk token outputs under $\mathbf{S}_{[i-1]}=\mathbf{0}$, depend only on tokens in chunk $i$ and can be computed in parallel before $\mathbf{S}_{[i-1]}$ is known. Once $\mathbf{S}_{[i-1]}$ is obtained, $\mathbf{S}_{[i]}$ and the chunk outputs are updated with the inter-chunk contribution~\citep{kimi2026k3}.

\subsection{Context Parallelism for Full Attention}
\label{sec:cp_full_attention}
\begin{figure}[t]
    \centering
    \begin{subfigure}[t]{0.47\columnwidth}
        \centering
        \includegraphics[width=\textwidth]{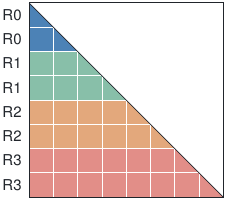}
        \caption{Contiguous partitioning}
        \label{fig:zigzag_partitioning_a}
    \end{subfigure}\hfill
    \begin{subfigure}[t]{0.47\columnwidth}
        \centering
        \includegraphics[width=\textwidth]{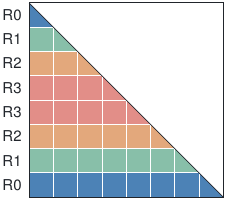}
        \caption{Zigzag partitioning}
        \label{fig:zigzag_partitionißng_b}
    \end{subfigure}
    \caption{Contiguous and zigzag partitioning with 8 chunks distributed on 4 ranks. Colors indicate the ownership, and shaded areas indicate the attention computation with causal masking.}
    \label{fig:zigzag_partitioning}
\end{figure}

CP for full attention partitions long sequences across devices along the sequence dimension. Representative methods compute attention across ranks by exchanging key-value blocks in a ring topology, as in Ring Attention~\citep{liu2023ring}, redistributing attention heads via all-to-all collectives, as in DeepSpeed-Ulysses~\citep{jacobs2023ulysses}, or combining both strategies, as in USP~\citep{fang2024usp}. However, under causal masking, later queries attend to longer key-value prefixes. Splitting a sequence into $P$ contiguous partitions across $P$ ranks therefore assigns each rank the same number of tokens, but causes severe computation imbalance~\citep{brandon2023striped}, as shown in Figure~\ref{fig:zigzag_partitioning}(a).

Zigzag partitioning addresses this imbalance by splitting the sequence into $2P$ equal chunks $C_0,\ldots,C_{2P-1}$ and assigning rank $r$ the pair $(C_r,C_{2P-1-r})$ for $r=0,\ldots,P-1$~\citep{grattafiori2024llama,yang2025context}. Pairing an early chunk $C_r$ with a late chunk $C_{2P-1-r}$ balances the number of causal query-key pairs across ranks, as shown in Figure~\ref{fig:zigzag_partitioning}(b).

In hybrid architectures with linear and full attention layers~\citep{sun2025lasp2,kimi2025linear,kimi2026k3}, using the zigzag partitioning, two chunks on a rank are not logically contiguous. Therefore, linear attention requires two incoming states summarizing the prefixes before $C_r$ and $C_{2P-1-r}$.

\subsection{Context Parallelism for Linear Attention}
\label{sec:cp_linear_attention}

\paragraph{LASP.}
\label{sec:related_lasp}
LASP~\citep{sun2025lasp} partitions the sequence into contiguous segments across ranks and propagates the boundary recurrent state sequentially via point-to-point (P2P) communication. Each rank computes its local segment contribution, waits for the incoming state from the preceding rank to update its outputs and outgoing state, and reverses this sequential chain during backpropagation. Although the per-rank communication volume is only $\mathcal{O}(D)$ for state size $D$, the sequential dependency across ranks results in an $\mathcal{O}(P)$ communication depth that scales linearly with the CP size $P$.

\begin{figure*}[!b]
    \centering
    \begin{minipage}[b]{0.423\textwidth}
        \begin{subfigure}[b]{\linewidth}
            \centering
            \includegraphics[width=\linewidth]{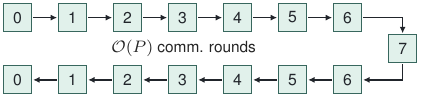}
            \caption{LASP}
            \label{fig:bfps_overview_a}
        \end{subfigure}
        \par\medskip
        \begin{subfigure}[b]{\linewidth}
            \centering
            \includegraphics[width=\linewidth]{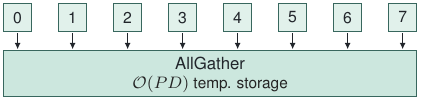}
            \caption{KCP}
            \label{fig:bfps_overview_b}
        \end{subfigure}
    \end{minipage}\hfill
    \begin{subfigure}[b]{0.537\textwidth}
        \centering
        \includegraphics[width=\linewidth]{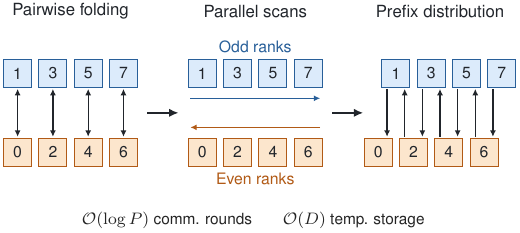}
        \caption{\textbf{BFPS} (Ours)}
        \label{fig:bfps_overview_c}
    \end{subfigure}
    \caption{Communication under zigzag partitioning for $P=8$. Numbers denote ranks and $D$ is the summary size. LASP relies on sequential transitions, and KCP gathers all summaries before local prefix recovery. In BFPS, adjacent ranks exchange summaries for folding. Colored arrows show the logical scan order for the first half (odd ranks) and the second half (even ranks). In the final P2P round, all ranks concurrently send prefix information to the previous rank.}
    \label{fig:bfps_overview}
\end{figure*}

\paragraph{LASP-2.}
\label{sec:related_lasp2}
To eliminate the sequential dependency of LASP, LASP-2~\citep{sun2025lasp2} computes local state contribution of each segment and exchanges these states across all ranks via an AllGather collective, which can be overlapped with local computation and extended to hybrid models (LASP-2H). For linear attention with additive or scalar-gated updates, each rank recovers its incoming state by summing the gathered contributions from preceding segments. Obviously, AllGather requires $\mathcal{O}(PD)$ per-rank communication volume and temporary storage, and direct state summation cannot recover the incoming state under non-diagonal transitions such as KDA.

\paragraph{ZeCO.}
\label{sec:related_zeco}
ZeCO~\citep{chou2025zeco} introduces the All-Scan collective primitive to pipeline boundary-state propagation for GLA~\citep{yang2024gla}. By partitioning the recurrent state along the key dimension into independent blocks, each rank can receive, update, and forward state blocks in a pipeline that overlaps with local computation, achieving $\mathcal{O}(D)$ per-rank communication volume and temporary storage. However, this row-wise pipelining relies on diagonal state transitions where key channels evolve independently, and therefore cannot be applied to models with non-diagonal transition matrices $\mathbf{M}_t$, such as GDN and KDA, where rows of the state are coupled.

\paragraph{KCP and FLA-CP.}
\label{sec:related_kcp}
To support non-diagonal transitions, KDA Context Parallelism (KCP)~\citep{kimi2026k3} computes the cumulative transition matrix $\mathbf{M}_{[i]}$ and local state contribution $\mathbf{B}_{[i]}$ in \Eqref{eq:chunkwise_recurrence} independently on each segment, exchanges both tensors across all ranks via AllGather, and sequentially composes preceding segments on each rank to recover the incoming state. The CP implementation in Flash Linear Attention (FLA-CP)~\citep{yang2024fla} adopts this AllGather-and-local-scan mechanism and extends it to zigzag partitioning by gathering the two segment summaries from each rank and reordering them into logical sequence order before local prefix recovery. However, gathering all summaries across ranks still incurs $\mathcal{O}(PD)$ communication volume and temporary storage per rank.

Table~\ref{tab:cp_comparison} summarizes existing CP methods for linear attention. Under zigzag partitioning and non-diagonal transitions, existing methods either require $\mathcal{O}(P)$ sequential communication steps or incur $\mathcal{O}(PD)$ per-rank communication volume and temporary storage, motivating our BFPS design.

\section{Method}

Figure~\ref{fig:bfps_overview} compares how LASP, KCP, and Bidirectional Folded Prefix Scan (BFPS) recover boundary states under zigzag partitioning. We first formulate this problem as an order-preserving prefix scan over chunk-level affine summaries. We then describe the forward and backward passes of BFPS, followed by head-group pipelining and a complexity analysis.

\begin{figure*}[!t]
    \centering
    \includegraphics[width=\textwidth]{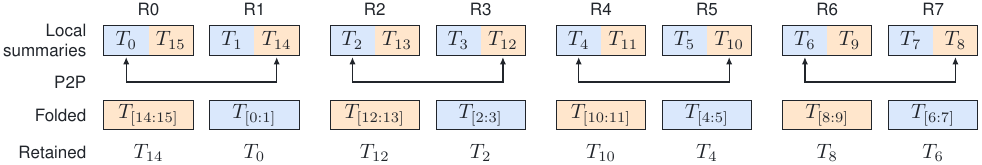}
    \caption{Illustration of pairwise folding for $P=8$. Adjacent rank pairs exchange one summary and compose contiguous two-chunk intervals in parallel.}
    \label{fig:bfps_stage1}
\end{figure*}

\subsection{Affine Summary Composition and Prefix Recovery}
\label{sec:affine_summary_composition}
From \Eqref{eq:chunkwise_recurrence}, the state transition across chunk $C_i$ is an affine mapping $T_i: \mathbf{S} \mapsto \mathbf{M}_{[i]}\mathbf{S} + \mathbf{B}_{[i]}$, which is referred to as a summary, $T_i = (\mathbf{M}_{[i]}, \mathbf{B}_{[i]})$, with the size $D = d_k^2 + d_k d_v$ per head. For two consecutive chunks $C_a$ and $C_b$, applying $T_a$ followed by $T_b$ gives a composite summary $T_a \otimes T_b$:
\begin{equation}
\begin{aligned}
    T_a \otimes T_b
    &= (\mathbf{M}_{[a]}, \mathbf{B}_{[a]}) \otimes (\mathbf{M}_{[b]}, \mathbf{B}_{[b]}) \\
    &= \big(\mathbf{M}_{[b]}\mathbf{M}_{[a]},\; \mathbf{M}_{[b]}\mathbf{B}_{[a]} + \mathbf{B}_{[b]}\big).
\end{aligned}
    \label{eq:summary_composition}
\end{equation}
The operator $\otimes$ is associative, enabling parallel prefix scans across chunks~\citep{blelloch1993prefix,martin2018parallelizing}. Since $\otimes$ is neither commutative nor invertible, all compositions must preserve the logical sequence order. For a contiguous range of chunks $C_a, \ldots, C_b$, we denote $T_{[a:b]} = T_a \otimes T_{a+1} \otimes \cdots \otimes T_b$.

\begin{figure*}[!b]
    \centering
    \begin{subfigure}[t]{0.48\textwidth}
        \centering
        \includegraphics[width=\textwidth]{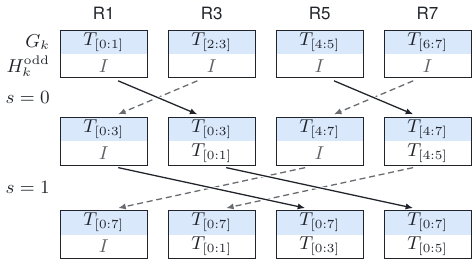}
        \caption{Odd ranks}
        \label{fig:bfps_stage2_a}
    \end{subfigure}
    \hfill
    \begin{subfigure}[t]{0.48\textwidth}
        \centering
        \includegraphics[width=\textwidth]{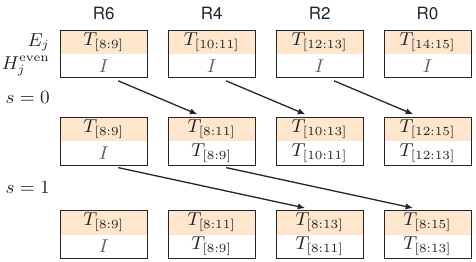}
        \caption{Even ranks}
        \label{fig:bfps_stage2_b}
    \end{subfigure}
    \caption{Illustration of dual-domain parallel prefix scans for $P=8$ in $(\log_2 P - 1)$ rounds. (a) Odd ranks run a bidirectional P2P scan over the first half. Solid arrows prepend to both $G_k$ and $H_k^{\mathrm{odd}}$, and dashed arrows append to $G_k$ only. (b) Even ranks concurrently run a unidirectional P2P scan over the second half in descending rank order, producing $E_j$ and $H_j^{\mathrm{even}}$.}
    \label{fig:bfps_stage2}
\end{figure*}

Under zigzag partitioning across a power-of-two number of ranks $P$, the sequence is divided into $2P$ equal chunks $C_0, \ldots, C_{2P-1}$, and rank $r$ holds pair $(C_r, C_{2P-1-r})$. Here, $C_r$ is in the first half of the sequence and $C_{2P-1-r}$ is in the second half. Let $H_i = T_{[0:i-1]}$ denote the exclusive prefix summary before $C_i$, with $H_0 = I = (\mathbf{I}, \mathbf{0})$. Given the initial state $\mathbf{S}_{\mathrm{init}}$, the incoming state of $C_i$ is recovered as $\mathbf{S}_i^{\mathrm{in}} = H_i(\mathbf{S}_{\mathrm{init}})$. Each rank $r$ therefore needs to compute two prefix summaries, $H_r$ and $H_{2P-1-r}$. However, $C_r$ and $C_{2P-1-r}$ are separated in the logical sequence. Treating the $2P$ chunks in a standard parallel prefix scan requires each rank to maintain two scan states and exchange two messages per round. Therefore, we propose BFPS for the zigzag layout.

\subsection{Bidirectional Folded Prefix Scan}
\label{sec:bfps}
With $P$ ranks, BFPS processes in three different stages: (1) \emph{pairwise folding}, where adjacent rank pairs exchange one summary to form a contiguous two-chunk interval. (2) \emph{dual-domain parallel prefix scans}, where odd ranks scan the first half of the sequence while even ranks concurrently scan the second half. (3) \emph{prefix distribution and local recovery}, where the prefix of each chunk is recovered with an extra communication round, and the incoming boundary states are computed. The following paragraph and Figures~\ref{fig:bfps_stage1}-\ref{fig:bfps_stage3} illustrate the three stages in detail.
The pseudocode for BFPS is shown in Appendix~\ref{app:algorithm}.

\begin{figure*}[!t]
    \centering
    \includegraphics[trim=0 1bp 0 1bp,width=0.98\textwidth]{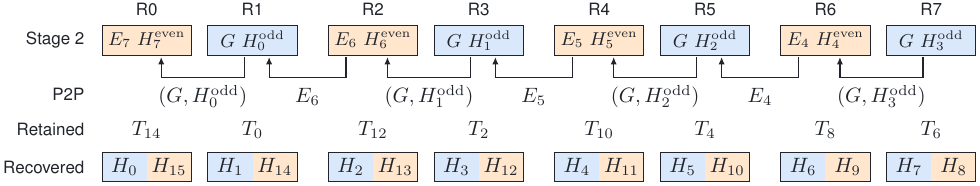}
    \caption{Illustration of prefix distribution and local recovery for $P=8$. All leftward P2P messages run concurrently in one round, after which each rank locally reconstructs both prefix summaries $H_i$ via \Eqref{eq:bfps_recovery} and evaluates $\mathbf{S}_i^{\mathrm{in}} = H_i(\mathbf{S}_{\mathrm{init}})$.}
    \label{fig:bfps_stage3}
\end{figure*}

\begin{figure*}[!b]
    \centering
    \includegraphics[trim=0 1bp 0 1bp,width=0.98\textwidth]{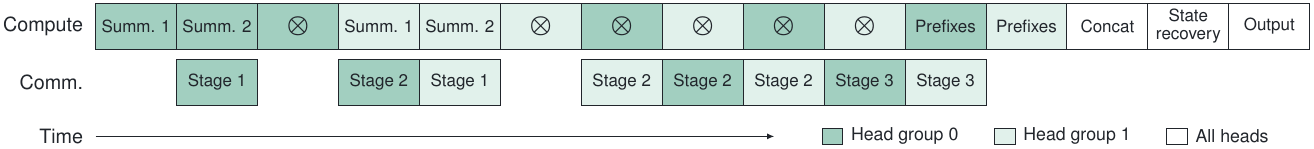}
    \caption{BFPS pipeline for two head groups. In Stage~1, each rank exchanges its first local summary while computing the second. In Stages~2 and~3, communication for one head group overlaps with summary composition for the other.}
    \label{fig:bfps_overlap}
\end{figure*}

\paragraph{Pairwise Folding.}
For $k \in \{0, \ldots, P/2 - 1\}$ and $j = P - 1 - k \in \{P/2, \ldots, P - 1\}$, adjacent ranks $2k$ and $2k+1$ form a pair. Rank $2k$ holds chunks $(C_{2k}, C_{2j+1})$ and rank $2k+1$ holds chunks $(C_{2k+1}, C_{2j})$. Each rank first computes the summaries $T_i$ of its local chunks. Then, all pairs exchange one summary in parallel via P2P communication, with rank $2k$ sending $T_{2k}$ to rank $2k+1$ and rank $2k+1$ sending $T_{2j}$ to rank $2k$. Once receiving the adjacent summary, each rank uses to continuous chunks to~compose~an~interval,
\begin{equation}
\begin{aligned}
    T_{[2k:2k+1]} &= T_{2k} \otimes T_{2k+1} &&\quad (\text{on rank } 2k+1), \\
    T_{[2j:2j+1]} &= T_{2j} \otimes T_{2j+1} &&\quad (\text{on rank } 2k).
\end{aligned}
    \label{eq:bfps_folding}
\end{equation}

After folding, odd ranks $1, 3, \ldots, P-1$ hold interval summary $T_{[0:1]}, \ldots, T_{[P-2:P-1]}$ for the first half in an ascending rank order, while even ranks $P-2, P-4, \ldots, 0$ hold $T_{[P:P+1]}, \ldots, T_{[2P-2:2P-1]}$ for the second half in descending rank order, as shown in Figure~\ref{fig:bfps_stage1}. Note that each rank retains the received summary, $T_{2k}$ or $T_{2j}$, to recover the incoming boundary states in the third stage.

\paragraph{Dual-Domain Parallel Prefix Scans.}
In the second stage, odd and even ranks enter two disjoint domains of $P/2$ ranks each and execute $\log_2 P - 1$ scan rounds concurrently, indexed by $s = 0, \ldots, \log_2 P - 2$. Because all second-half chunks require $T_{[0:P-1]}$ as a common prefix, the odd domain uses bidirectional P2P exchanges to compute both $T_{[0:P-1]}$ and its local exclusive prefixes. Concurrently, the even domain scans within the second half using unidirectional P2P forwarding.

In the odd domain, rank $2k+1$ initializes its partial aggregate $G_k = T_{[2k:2k+1]}$ and exclusive prefix $H_k^{\mathrm{odd}} = I$. In round $s$, the $P/2$ indices are grouped into consecutive blocks of size $2^{s+1}$. Within each block, each index $k$ in the first half pairs with index $k + 2^s$ in the second half, and the pair exchanges their current aggregates via bidirectional P2P communication to update
\begin{equation}
\begin{alignedat}{2}
    G_k &\leftarrow G_k \otimes G_{k+2^s}, &\quad H_k^{\mathrm{odd}} &\leftarrow H_k^{\mathrm{odd}}, \\
    G_{k+2^s} &\leftarrow G_k \otimes G_{k+2^s}, &\quad H_{k+2^s}^{\mathrm{odd}} &\leftarrow G_k \otimes H_{k+2^s}^{\mathrm{odd}}.
\end{alignedat}
    \label{eq:bfps_odd_scan}
\end{equation}
For example, in the first round of Figure~\ref{fig:bfps_stage2}, rank 1 and rank 3 both obtain $T_{[0:3]}$. Rank 3 also updates its exclusive prefix to $T_{[0:1]}$, while rank 1 retains $I$.

In the even domain, rank $2k$, indexed by $j = P - 1 - k$ in logical order, initializes the inclusive prefix $E_j = T_{[2j:2j+1]}$ and exclusive prefix $H_j^{\mathrm{even}} = I$. In round $s$, index $j$ sends the current $E_j$ to index $j + 2^s$ via unidirectional P2P forwarding, and upon receiving $E_{j - 2^s}$, updates
\begin{equation}
    E_j \leftarrow E_{j-2^s} \otimes E_j, \qquad H_j^{\mathrm{even}} \leftarrow E_{j-2^s} \otimes H_j^{\mathrm{even}}.
    \label{eq:bfps_even_scan}
\end{equation}
After $\log_2 P - 1$ rounds, all odd ranks converge to the first-half aggregate $G = T_{[0:P-1]}$ along with their exclusive prefixes $H_k^{\mathrm{odd}} = T_{[0:2k-1]}$, while each even rank holds $E_j = T_{[P:2j+1]}$ and $H_j^{\mathrm{even}} = T_{[P:2j-1]}$, as illustrated in Figure~\ref{fig:bfps_stage2}.

Since the even ranks compute their prefixes using only summaries from the second half, the two scans can proceed in parallel, making BFPS efficient for large scale training.

\paragraph{Prefix Distribution and Local Recovery.}
In the final stage, BFPS runs a single P2P round in which every rank $r > 0$ sends one message to rank $r - 1$: odd rank $2k+1$ sends $(G, H_k^{\mathrm{odd}})$ to rank $2k$, and even rank $2k$ with $k > 0$ sends $E_j$ to rank $2k-1$. Since $E_{j-1} = T_{[P:2j-1]} = H_j^{\mathrm{even}}$, each odd rank $2k+1$ obtains its second-half prefix $H_j^{\mathrm{even}}$ from rank $2k+2$, with $H_{P/2}^{\mathrm{even}} = I$ on boundary rank $P-1$.

Combining $G$, $H_k^{\mathrm{odd}}$, $H_j^{\mathrm{even}}$, and the single-chunk summary retained from Stage~1, each rank locally reconstructs the exclusive prefixes for both of its chunks:
\begin{equation}
\begin{aligned}
    &\text{On even rank } 2k: \\
    &\quad H_{2k}   = H_k^{\mathrm{odd}}, \quad H_{2j+1} = G \otimes H_j^{\mathrm{even}} \otimes T_{2j}, \\
    &\text{On odd rank } 2k+1: \\
    &\quad H_{2k+1} = H_k^{\mathrm{odd}} \otimes T_{2k}, \quad H_{2j} = G \otimes H_j^{\mathrm{even}}.
\end{aligned}
    \label{eq:bfps_recovery}
\end{equation}
Given the initial state $\mathbf{S}_{\mathrm{init}}$, each rank recovers the incoming boundary states $\mathbf{S}_i^{\mathrm{in}} = H_i(\mathbf{S}_{\mathrm{init}})$ and then computes the local outputs, as illustrated in Figure~\ref{fig:bfps_stage3}.

The backward pass mirrors the forward pass in reverse sequence order. With the reversal symmetry of zigzag partitioning, each rank swaps its two local backward summaries and reuses the same BFPS scan.

\begin{figure*}[!t]
    \centering
    \includegraphics[width=0.43\textwidth,trim=0 2.25bp 0 2.25bp]{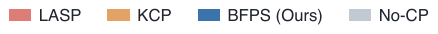}\\[2pt]
    \begin{subfigure}[t]{0.485\textwidth}
        \centering
        \includegraphics[width=\textwidth,trim=0 2.25bp 0 2.25bp]{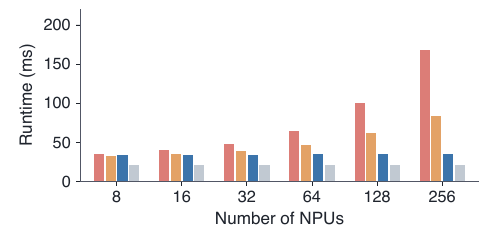}
        \caption{KDA operator runtime ($16\text{K}$ per NPU)}
        \label{fig:main_scaling_a}
    \end{subfigure}\hfill
    \begin{subfigure}[t]{0.485\textwidth}
        \centering
        \includegraphics[width=\textwidth,trim=0 2.25bp 0 2.25bp]{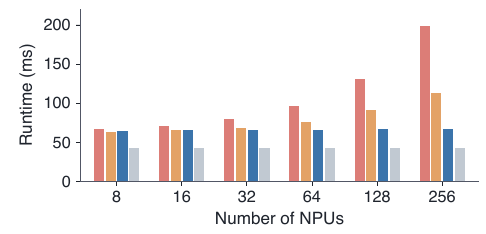}
        \caption{KDA operator runtime ($32\text{K}$ per NPU)}
        \label{fig:main_scaling_b}
    \end{subfigure}
    \\[6pt]
    \includegraphics[width=0.36\textwidth,trim=0 2.25bp 0 2.25bp]{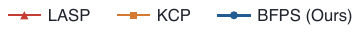}\\[2pt]
    \begin{subfigure}[t]{0.485\textwidth}
        \centering
        \includegraphics[width=\textwidth,trim=0 2.25bp 0 2.25bp]{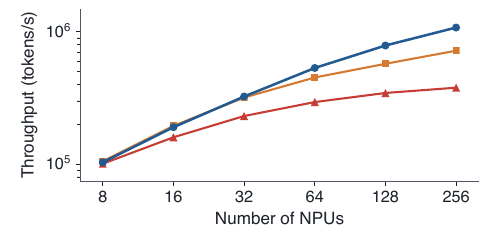}
        \caption{Training throughput ($1\text{K}$ per NPU)}
        \label{fig:main_scaling_c}
    \end{subfigure}\hfill
    \begin{subfigure}[t]{0.485\textwidth}
        \centering
        \includegraphics[width=\textwidth,trim=0 2.25bp 0 2.25bp]{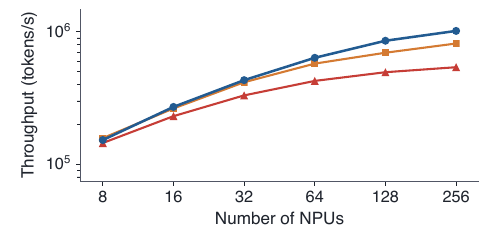}
        \caption{Training throughput ($2\text{K}$ per NPU)}
        \label{fig:main_scaling_d}
    \end{subfigure}
    \caption{Scalability of BFPS under zigzag partitioning on 8 to 256 Ascend 950DT NPUs. (a-b) compare the KDA operator runtime of 16\text{K} and 32\text{K} sequence length per NPU, and BFPS shows the stable performance over others. (c-d) compare the end-to-end training throughput of a 1B hybrid model, with 1\text{K} and 2\text{K} sequence length per NPU, and BFPS achieves the highest throughput.}
    \label{fig:main_scaling}
\end{figure*}

\subsection{Computation and Communication Overlap}
\label{sec:overlap}

Boundary recovery in BFPS alternates between local summary operations and $\log_2 P + 1$ rounds of P2P communication. Figure~\ref{fig:bfps_overlap} illustrates two levels of overlap for $P=8$. First, within Stage~1, each rank computes the summary to be transmitted first. Even rank $2k$ computes $T_{2k}$ before $T_{2j+1}$, while odd rank $2k+1$ computes $T_{2j}$ before $T_{2k+1}$. As soon as the outgoing summary is ready, each rank launches the asynchronous Stage~1 P2P exchange and computes the second local summary at the same time.

To extend overlap across Stages~2 and~3, we exploit the independence of attention heads and split the heads into two groups, each with its own communication stream. The two groups are pipelined so that one group transfers run concurrently with the other group summary composition. Once finishing Stage~3, we concatenate summaries across heads and execute boundary-state recovery and output computation. Using two groups hides P2P latency while keeping individual transfers large and launch overhead low.

\subsection{Complexity Analysis}
\label{sec:complexity}

We analyze the theoretical communication and memory complexities of BFPS for sequence length $L$ across $P$ ranks, where $D = d_k^2 + d_k d_v$ denotes the affine summary size. Table~\ref{tab:cp_comparison} summarizes the comparison with existing methods.

\paragraph{Communication complexity.}
BFPS completes boundary recovery in $\log_2 P + 1 = \mathcal{O}(\log P)$ P2P rounds across its three stages. One round for pairwise folding, $\log_2 P - 1$ rounds for dual-domain parallel scans, and one additional round for prefix distribution. Because each rank exchanges only a constant number of summaries per round, the communication volume per rank is $\mathcal{O}(D \log P)$. By contrast, under zigzag partitioning, sequential state passing (LASP) transfers only $\mathcal{O}(D)$ per rank but incurs $\mathcal{O}(P)$ sequential communication rounds, and AllGather-based methods incur $\mathcal{O}(PD)$ per-rank communication volume.

\paragraph{Temporary storage.}
Both BFPS and LASP maintain $\mathcal{O}(D)$ peak temporary storage per rank, independent of $P$. During the BFPS scan, each rank only maitains a partial aggregate and an exclusive prefix. Once the received summary is combined, it can be discarded. LASP transfers boundary states sequentially. In contrast, AllGather-based methods must buffer all summaries simultaneously, requiring $\mathcal{O}(PD)$ temporary storage per rank.

\section{Experiments}
\label{sec:experiments}

We evaluate how KDA operator runtime and training throughput scale with the number of NPUs. Our 1B hybrid model interleaves three KDA layers with one MLA layer. See Appendix~\ref{app:setup} for details.

All our experiments are conducted on a cluster with $256$ Ascend 950DT NPUs. The model is trained with FSDPTurbo, an open-source distributed training library for Ascend NPUs built on PyTorch FSDP2.

In the following experiments, we compare BFPS against several CP baselines under zigzag partitioning. We adapt LASP~\citep{sun2025lasp} to zigzag partitioning with same sequential transitions. LASP-2~\citep{sun2025lasp2} has the same AllGather communication as KCP, so we only report KCP as the representative AllGather baseline. ZeCO~\citep{chou2025zeco} relies on diagonal state transitions and therefore cannot be applied to KDA. For reference, we also measure the runtime of the KDA operator without context parallelism (No-CP) using the same sequence length.

\begin{figure}[!t]
    \centering
    \includegraphics[width=\columnwidth]{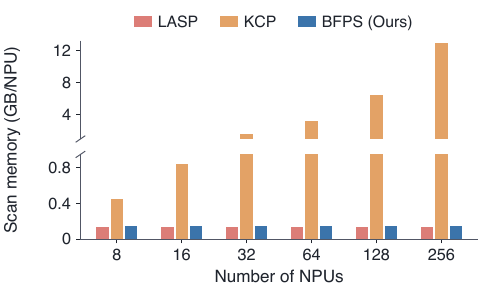}
    \caption{Temporary memory for the KDA scan under zigzag partitioning.}
    \label{fig:comm_mem}
\end{figure}

\subsection{Runtime and Throughput Scalability}
\label{sec:exp_main}

In this section, we first evaluate the runtime of the KDA operator, and then measure the end-to-end training throughput of a 1B hybrid model. Both experiments are conducted from 8 to 256 NPUs. For runtime, we measure the combined forward and backward time, including local computation, summary composition, communication, and boundary state recovery. For throughput, we report the number of processed tokens per second.

\paragraph{Operator runtime.}
As shown in Figure~\ref{fig:main_scaling}(a-b), the KDA operator runtime with BFPS remains nearly constant. From 8 to 256 NPUs, the runtime increase is only $5.9\%$ at $16\text{K}$ and $3.4\%$ at $32\text{K}$ per NPU. In contrast, the runtime of LASP and KCP grows with the CP size. This is consistent with our complexity analysis, as LASP requires a linear number of sequential communication rounds and KCP gathers summaries from all ranks. On 256 NPUs, BFPS achieves $4.75\times$ and $2.36\times$ speedups over LASP and KCP, respectively, at a sequence length of $16\text{K}$ per NPU.

\paragraph{Training throughput.}
Figure~\ref{fig:main_scaling}(c-d) compares the end-to-end training throughput of LASP, KCP, and BFPS on our 1B hybrid model. Due to the memory requirements of MLA layers for long sequences, we evaluate training throughput at sequence lengths of $1\text{K}$ and $2\text{K}$ per NPU, and BFPS shows higher throughput than LASP and KCP, especially at larger CP sizes. On 256 NPUs, BFPS achieves $1.50\times$ and $1.25\times$ the training throughput of KCP at $1\text{K}$ and $2\text{K}$ per NPU, respectively.

Detailed results for runtime and throughput are provided in Appendix~\ref{app:runtime_throughput}.

\subsection{Temporary Memory}
\label{sec:exp_mem}

We measure the temporary memory usage for the KDA scan during boundary state recovery. Since the KDA scan operates on affine summaries, the temporary memory usage is independent of sequence length. As shown in Figure~\ref{fig:comm_mem}, KCP requires over 0.4~GB of temporary memory per NPU on 8 NPUs and over 12~GB on 256 NPUs because each rank gathers and stores summaries from all other ranks. In comparison, with larger CP sizes, BFPS has more scan rounds but maintains the same number of summaries. Therefore, BFPS consistently uses around 140~MB per NPU across all CP sizes, close to LASP. On 256 NPUs, BFPS saves temporary memory for the KDA scan by $98.9\%$ compared with KCP. Detailed results are provided in Appendix~\ref{app:temporary_memory}.

\subsection{Ablation Study}
\label{sec:exp_ablation}

\begin{table}[!t]
    \centering
    \caption{KDA operator speedup of BFPS over KCP-P2P across 8 to 256 NPUs.}
    \label{tab:folding_speedup}
    \small
    \setlength{\tabcolsep}{2pt}
    \begin{tabular*}{\columnwidth}{@{\extracolsep{\fill}}lcccccc@{}}
        \toprule
        & \multicolumn{6}{c}{Number of NPUs} \\
        \cmidrule(lr){2-7}
        Length & 8 & 16 & 32 & 64 & 128 & 256 \\
        \midrule
        $16\text{K}$ & $1.04\times$ & $1.06\times$ & $1.09\times$ & $1.11\times$ & $1.13\times$ & $\mathbf{1.15}\times$ \\
        $32\text{K}$ & $1.02\times$ & $1.03\times$ & $1.04\times$ & $1.05\times$ & $1.06\times$ & $\mathbf{1.07}\times$ \\
        \bottomrule
    \end{tabular*}
\end{table}

We also compare BFPS with KCP-P2P, a variant of KCP that replaces AllGather with a simple P2P recursive doubling scan. Table~\ref{tab:folding_speedup} summarizes the results. The speedup of BFPS over KCP-P2P keeps increasing with the CP size, reaching $1.15\times$ at $16\text{K}$ and $1.07\times$ at $32\text{K}$ per NPU on 256 NPUs. This demonstrates that BFPS is more efficient than KCP-P2P for large-scale training. Appendices~\ref{app:algorithm} and~\ref{app:ablation} detail the algorithms and the ablation results, respectively.

\section{Conclusion and Future Work}
\label{sec:conclusion}

In this work, we propose Bidirectional Folded Prefix Scan (BFPS), a CP strategy for linear attention that supports both zigzag partitioning and non-diagonal state transitions.
Pairwise folding allows BFPS to scan the two halves of the sequence in parallel without redistributing chunks, which avoids the sequential state passing of LASP and the AllGather of KCP. Each rank recovers both boundary states in $\mathcal{O}(\log P)$ communication rounds using $\mathcal{O}(D)$ temporary memory. On 256 Ascend 950DT NPUs, BFPS accelerates the KDA operator by $4.75\times$ over LASP and $2.36\times$ over KCP at a sequence length of $16\text{K}$ per NPU.
At $1\text{K}$ per NPU, BFPS achieves $2.85\times$ the end-to-end training throughput of LASP and $1.50\times$ that of KCP on our 1B hybrid model.

In this future, we plan to scale BFPS across supernodes scenarios, and will explore topology-aware rank placement and hierarchical scan methods to further improve the CP efficiency.

\clearpage
\appendix
\onecolumn
\counterwithin{algorithm}{section}
\counterwithin{figure}{section}
\counterwithin{table}{section}
\renewcommand{\thealgorithm}{\thesection\arabic{algorithm}}
\renewcommand{\thefigure}{\thesection\arabic{figure}}
\renewcommand{\thetable}{\thesection\arabic{table}}
\renewcommand{\theHalgorithm}{app.\thesection.\arabic{algorithm}}
\renewcommand{\theHfigure}{app.\thesection.\arabic{figure}}
\renewcommand{\theHtable}{app.\thesection.\arabic{table}}
\renewcommand{\algorithmicrequire}{\textbf{Input}}
\renewcommand{\algorithmicensure}{\textbf{Output}}
\setlength{\intextsep}{9pt plus 2pt minus 2pt}

\section{Algorithm Details}
\label{app:algorithm}
\subsection{Pseudocode of BFPS}
\label{app:bfps}

Algorithm~\ref{alg:bfps} gives the detailed BFPS in Section~\ref{sec:bfps} for $P=2^m$ ranks, where $m\geq 1$. For each pair of ranks $2k$ and $2k+1$, we use $j=P-1-k$ to index the corresponding interval in the second half. All pairs execute in parallel. Each update uses the summaries available at the start of the round.

\begin{algorithm}[H]
\caption{Bidirectional Folded Prefix Scan (BFPS)}
\label{alg:bfps}
\small
\definecolor{scanBlue}{HTML}{3B74AB}
\newcommand{\scanComment}[1]{\textcolor{scanBlue}{\textit{// #1}}}
\newcommand{\scanStage}[1]{\item[]\scanComment{#1}}
\renewcommand{\algorithmiccomment}[1]{\hfill\makebox[.42\linewidth][l]{\scanComment{#1}}}
\begin{algorithmic}[1]
\REQUIRE Local summaries $T_r$ and $T_{2P-1-r}$ on each rank $r$
\ENSURE Exclusive prefixes $H_r$ and $H_{2P-1-r}$ on each rank $r$
\scanStage{Stage 1. Pairwise folding}
\STATE Exchange $T_{2k}$ on rank $2k$ and $T_{2j}$ on rank $2k+1$. Retain the received summaries.
\STATE Rank $2k+1$ sets $G_k\gets T_{2k}\otimes T_{2k+1}$ and $H_k^{\mathrm{odd}}\gets I$.
\STATE Rank $2k$ sets $E_j\gets T_{2j}\otimes T_{2j+1}$ and $H_j^{\mathrm{even}}\gets I$.
\scanStage{Stage 2. Dual-domain parallel prefix scans}
\FOR{$s=0,\ldots,m-2$ with $d=2^s$}
  \FORALL{ranks $r$ \textbf{in parallel}}
    \IF[Odd ranks scan the first half]{$r=2k+1$}
      \STATE Set $q\gets k\mathbin{\mathrm{XOR}}d$ and exchange $G_k$ with $G_q$ on rank $2q+1$.
      \STATE \algorithmicif\ $q<k$ \algorithmicthen\ $H_k^{\mathrm{odd}}\gets G_q\otimes H_k^{\mathrm{odd}}$
      \STATE $G_k\gets G_q\otimes G_k$ if $q<k$, and $G_k\otimes G_q$ otherwise.
    \ELSE[Even ranks scan the second half]
      \STATE Send $E_j$ to rank $2(k-d)$ if $k\geq d$.
      \IF{$j-d\geq P/2$}
        \STATE Receive $E_{j-d}$ from rank $2(k+d)$.
        \STATE $E_j\gets E_{j-d}\otimes E_j$, \quad $H_j^{\mathrm{even}}\gets E_{j-d}\otimes H_j^{\mathrm{even}}$
      \ENDIF
    \ENDIF
  \ENDFOR
\ENDFOR
\scanStage{Stage 3. Prefix distribution and local recovery}
\STATE Rank $2k+1$ sends $(G_k,H_k^{\mathrm{odd}})$ to rank $2k$. Rank $2k$ sends $E_j$ to rank $2k-1$ if $k>0$.
\STATE On rank $2k+1$, set $H_j^{\mathrm{even}}\gets E_{j-1}$ received from rank $2k+2$ if $j>P/2$, and $I$ otherwise.
\STATE On rank $2k$, set $H_{2k}\gets H_k^{\mathrm{odd}}$ and $H_{2j+1}\gets G_k\otimes H_j^{\mathrm{even}}\otimes T_{2j}$.
\STATE On rank $2k+1$, set $H_{2k+1}\gets H_k^{\mathrm{odd}}\otimes T_{2k}$ and $H_{2j}\gets G_k\otimes H_j^{\mathrm{even}}$.
\end{algorithmic}
\end{algorithm}

In the backward pass, chunk $C_i$ occupies position $2P-1-i$ in reverse sequence order. This reversal exchanges the two positions on each rank. We therefore swap the two local backward summaries and apply Algorithm~\ref{alg:bfps} with the same communication partners.

\subsection{Pseudocode of KCP-P2P}
\label{app:ptp}
In Algorithm~\ref{alg:ptp}, we replace the AllGather in KCP with a recursive doubling scan over the $2P$ chunks. Under zigzag partitioning, $\operatorname{rank}(i)=\min(i,2P-1-i)$ denotes the rank that holds chunk $C_i$. Each rank maintains an aggregate $A_i$ and an exclusive prefix $H_i$ for each of its two chunks.

\begin{algorithm}[H]
\caption{Recursive doubling under zigzag partitioning (KCP-P2P)}
\label{alg:ptp}
\small
\begin{algorithmic}[1]
\REQUIRE Local summaries $T_r$ and $T_{2P-1-r}$ on each rank $r$
\ENSURE Exclusive prefixes $H_r$ and $H_{2P-1-r}$ on each rank $r$
\STATE Set $A_i\gets T_i$ and $H_i\gets I$ for each local index $i\in\{r,2P-1-r\}$.
\FOR{$s=0,\ldots,m$}
  \STATE $d\gets 2^s$
  \STATE For each $i$ with $i+d<2P$, send $A_i$ to $\operatorname{rank}(i+d)$, using a local copy if $\operatorname{rank}(i+d)=r$.
  \FORALL{local indices $i\geq d$ in parallel}
    \STATE Read $A_{i-d}$ from $\operatorname{rank}(i-d)$.
    \STATE $A_i\gets A_{i-d}\otimes A_i$, \quad $H_i\gets A_{i-d}\otimes H_i$
  \ENDFOR
\ENDFOR
\end{algorithmic}
\end{algorithm}

\clearpage
\setlength{\intextsep}{4pt plus 1pt minus 1pt}
\captionsetup[table]{skip=3pt}
\captionsetup[figure]{skip=3pt}
\captionsetup[subfigure]{skip=3pt}
\subsection{Communication Patterns of BFPS and KCP-P2P}
\label{app:patterns}

KCP-P2P and BFPS both require $\log_2 P+1$ rounds. Figure~\ref{fig:app_patterns} compares their second round on eight Ascend 950DT NPUs.\footnote{See the \href{https://public-download.obs.cn-east-2.myhuaweicloud.com/ascend/\%E6\%98\%87\%E8\%85\%BE950\%20NPU\%E6\%9E\%B6\%E6\%9E\%84\%E7\%99\%BD\%E7\%9A\%AE\%E4\%B9\%A6.pdf\#page=30}{Ascend 950 NPU Architecture White Paper} and the HCCL APIs \href{https://www.hiascend.com/document/detail/en/CANNCommunityEdition/910/commlib/hcclug/docs/en/api_ref/comm_op_interface/HcclSend.md}{\texttt{HcclSend}} and batched \href{https://www.hiascend.com/en-sg/document/detail/en/CANNCommunityEdition/920/commlib/hcclug/docs/en/api_ref/comm_op_interface/HcclBatchSendRecv.md}{\texttt{HcclBatchSendRecv}}.} At this point, KCP-P2P doubles the scan distance to two chunks and BFPS starts Stage~2.

\begin{figure}[H]
\centering
\begingroup
\definecolor{firstSend}{HTML}{316DA5}
\definecolor{secondSend}{HTML}{BC601C}
\tikzset{
  appRank/.style={draw=black!85,fill=white,line width=.5pt,minimum size=19pt,
    inner sep=0pt,outer sep=.25pt,font=\sffamily\fontsize{8.5}{10}\selectfont},
  summaryArrow/.style={->,>=stealth,line width=.95pt,shorten <=1pt,shorten >=1pt},
  first/.style={summaryArrow,draw=firstSend},
  second/.style={summaryArrow,draw=secondSend}}
\newcommand{\scanRanks}{%
  \path[use as bounding box] (-12,-43) rectangle (150,43);
  \foreach \x/\even/\odd in {0/0/1,46/2/3,92/4/5,138/6/7}{
    \node[appRank] (r\even) at (\x,22) {R\even};
    \node[appRank] (r\odd) at (\x,-22) {R\odd};
  }}
\newcommand{\twoSends}[4]{%
  \draw[#3] ([yshift=3pt]r#1.east) -- ([yshift=3pt]r#2.west);
  \draw[#4] ([yshift=-3pt]r#2.west) -- ([yshift=-3pt]r#1.east);}
\begin{subfigure}[t]{.235\linewidth}
  \centering
  \begin{tikzpicture}[x=1pt,y=1pt]
    \path[use as bounding box] (-45,-43) rectangle (45,43);
    \foreach \i in {0,...,7}
      \coordinate (p\i) at ({35*cos(112.5-45*\i)},{35*sin(112.5-45*\i)});
    \foreach \i in {1,...,7}{
      \pgfmathtruncatemacro{\imax}{\i-1}
      \foreach \j in {0,...,\imax}
        \draw[black!43,line width=.38pt] (p\i) -- (p\j);
    }
    \foreach \i in {0,...,7}
      \node[appRank,minimum size=18pt] at (p\i) {R\i};
  \end{tikzpicture}
  \caption{Intra-node full mesh}
\end{subfigure}\hfill
\begin{subfigure}[t]{.36\linewidth}
  \centering
  \begin{tikzpicture}[x=1pt,y=1pt]
    \scanRanks
    \foreach \a/\b in {0/2,2/4,4/6,1/3,3/5,5/7}
      {\twoSends{\a}{\b}{first}{second}}
    \draw[first] ([xshift=3pt]r6.south) -- ([xshift=3pt]r7.north);
    \draw[first] ([xshift=-3pt]r7.north) -- ([xshift=-3pt]r6.south);
  \end{tikzpicture}
  \caption{KCP-P2P (14 summaries)}
\end{subfigure}\hfill
\begin{subfigure}[t]{.36\linewidth}
  \centering
  \begin{tikzpicture}[x=1pt,y=1pt]
    \scanRanks
    \foreach \a/\b in {6/4,4/2,2/0}
      \draw[second] (r\a.west) -- (r\b.east);
    \twoSends{1}{3}{first}{first}
    \twoSends{5}{7}{first}{first}
  \end{tikzpicture}
  \caption{BFPS (7 summaries)}
\end{subfigure}
\endgroup{}
\caption{Intra-node full mesh and one scan round. Blue and orange arrows carry first- and second-half summaries, respectively.}
\label{fig:app_patterns}
\end{figure}

The intra-node full mesh connects each Ascend 950DT NPU directly to the other seven NPUs. In KCP-P2P, rank~3 sends $T_{[11:12]}$ to rank~1 and $T_{[2:3]}$ to rank~5 over separate links. With successive synchronous \texttt{HcclSend} calls, rank~3 must wait for the first transfer to complete before starting the second. If sending one summary takes $\tau$, rank~3 thus spends approximately $2\tau$ sending both summaries in this round.

In BFPS, odd and even ranks scan the two halves in parallel after pairwise folding. Rank~3 sends only $T_{[2:3]}$ to rank~1, which takes $\tau$. Across all eight ranks, the number of summaries sent per head group in this round drops from 14 to 7.

\begingroup
\renewcommand{\arraystretch}{.94}
\setlength{\aboverulesep}{1pt}
\setlength{\belowrulesep}{1.5pt}
\section{Experimental Details}
\label{app:setup}
\subsection{Model Architecture}
\label{app:model}

In this section, we show the detailed architecture of the 1B hybrid model used in Section~\ref{sec:experiments}. This model is a variant of Kimi K3~\citep{kimi2026k3} with three KDA layers followed by one MLA layer, and we compare all CP methods on this hybrid model. We replace MoE layers with dense layers to avoid communication overhead from expert parallelism (EP). Besides, due to the huge memory demand from expanded keys and values, we reduce the MLA head count from 96 to 24 and retain 96 KDA heads. In this condition, the resulting hybrid model has 1.025B parameters (Table~\ref{tab:app_model}). Specific hyperparameters of this hybrid model are listed in Table~\ref{tab:app_model}.

\begin{table}[H]
\centering
\caption{Configuration of the 1B hybrid model.}
\label{tab:app_model}
\small
\begin{tabular*}{.48\linewidth}{@{\extracolsep{\fill}}lr@{}}
\toprule
Parameter & Value \\
\midrule
Number of layers & 4 \\
Hidden size & 3,072 \\
Dense FFN intermediate size & 6,144 \\
KDA heads & 96 \\
KDA head dimension & 128 \\
MLA heads & 24 \\
Training precision & BF16 \\
Summary precision & FP32 \\
\midrule
Total parameters & 1.025B \\
\bottomrule
\end{tabular*}
\end{table}

\subsection{Hardware and Software Configuration}
\label{app:hardware}

Our cluster has 32 nodes with eight Ascend 950DT NPUs each. Each CP group spans 1 to 32 nodes. We use HCCL for communication, Flash Linear Attention (FLA) for KDA benchmarks, and FSDPTurbo for end-to-end training. \mbox{Table~\ref{tab:app_software}} lists the versions of the key packages used in our experiments.

\begin{table}[H]
\centering
\caption{Software versions for the supplementary runs.}
\label{tab:app_software}
\small
\begin{tabular*}{.48\linewidth}{@{\extracolsep{\fill}}lr@{}}
\toprule
Package & Version \\
\midrule
CANN & 9.2.T550 \\
PyTorch & 2.10.0 \\
torch\_npu & 2.10.0.post8 \\
\bottomrule
\end{tabular*}
\end{table}
\endgroup

\setlength{\intextsep}{6pt plus 1pt minus 2pt}
\captionsetup[table]{skip=4pt}
\section{Additional Experimental Results}
\label{app:main_results}
\subsection{Runtime and Throughput Scalability}
\label{app:runtime_throughput}

Tables~\ref{tab:app_runtime} and~\ref{tab:app_throughput} report the results in Figure~\ref{fig:main_scaling} together with KCP-P2P. We fix the sequence length per NPU and vary the CP size from 8 to 256. We record the time of seven iterations after three warm-up iterations, then average the combined forward and backward time on each rank and report the largest one. Besides, we compute throughput using the total token count and the step time of the slowest rank.

\newcommand{\appScaleHeader}{%
\toprule
& & \multicolumn{6}{c}{Number of NPUs} \\
\cmidrule(lr){3-8}
Length & Method & 8 & 16 & 32 & 64 & 128 & 256 \\
\midrule}
\begin{table}[H]
\centering
\caption{KDA forward and backward runtime (ms) by sequence length per NPU. No-CP takes 21.00~ms at $16\text{K}$ and 42.08~ms at $32\text{K}$.}
\label{tab:app_runtime}
\small
\begin{tabular*}{.95\linewidth}{@{\extracolsep{\fill}}clrrrrrr@{}}
\appScaleHeader
\multirow{4}{*}{$16\text{K}$} & LASP & 35.28 & 39.57 & 47.91 & 65.00 & 99.80 & 168.10 \\
 & KCP & 32.43 & 35.55 & 38.57 & 46.35 & 61.99 & 83.56 \\
 & KCP-P2P & 34.70 & 35.85 & 37.06 & 38.14 & 39.36 & 40.58 \\
 & \textbf{BFPS} & 33.41 & 33.75 & 34.11 & 34.47 & 34.90 & 35.38 \\
\midrule
\multirow{4}{*}{$32\text{K}$} & LASP & 66.58 & 71.07 & 79.28 & 96.24 & 130.55 & 198.58 \\
 & KCP & 63.20 & 65.42 & 68.24 & 75.84 & 91.89 & 113.59 \\
 & KCP-P2P & 66.12 & 67.30 & 68.52 & 69.53 & 70.57 & 72.09 \\
 & \textbf{BFPS} & 64.88 & 65.25 & 65.65 & 66.02 & 66.48 & 67.08 \\
\bottomrule
\end{tabular*}
\end{table}

Table~\ref{tab:app_runtime} shows the KDA forward and backward runtime by sequence length per NPU. For the KDA operator, LASP, KCP-P2P, and BFPS use two groups of 48 heads each. KCP gathers all 96 heads together. On 256 NPUs, BFPS achieves speedups of $4.75\times$ over LASP and $2.36\times$ over KCP at a sequence length of $16\text{K}$ per NPU. At $32\text{K}$ per NPU, the corresponding speedups are $2.96\times$ and $1.69\times$, respectively.

\begin{table}[H]
\centering
\caption{End-to-end training throughput of the 1B hybrid model (tokens/s) across all NPUs at sequence lengths of $1\text{K}$ and $2\text{K}$ per NPU.}
\label{tab:app_throughput}
\small
\begin{tabular*}{.95\linewidth}{@{\extracolsep{\fill}}clrrrrrr@{}}
\appScaleHeader
\multirow{4}{*}{$1\text{K}$} & LASP & 100,650 & 159,394 & 230,871 & 294,413 & 344,933 & 378,271 \\
 & KCP & 105,169 & 194,409 & 318,662 & 451,784 & 573,360 & 720,361 \\
 & KCP-P2P & 89,984 & 163,379 & 291,304 & 470,940 & 718,442 & 978,270 \\
 & \textbf{BFPS} & 103,045 & 190,015 & 324,313 & 533,124 & 788,401 & 1,078,215 \\
\midrule
\multirow{4}{*}{$2\text{K}$} & LASP & 144,351 & 230,273 & 330,754 & 425,639 & 495,213 & 540,382 \\
 & KCP & 157,159 & 263,376 & 415,871 & 575,283 & 695,385 & 816,645 \\
 & KCP-P2P & 136,454 & 238,613 & 389,997 & 596,340 & 805,114 & 976,552 \\
 & \textbf{BFPS} & 151,951 & 270,592 & 431,241 & 636,598 & 856,739 & 1,016,839 \\
\bottomrule
\end{tabular*}
\end{table}

Table~\ref{tab:app_throughput} shows the end-to-end throughput of the 1B hybrid model. From the result, on 256 NPUs with a sequence length of $1\text{K}$ per NPU, BFPS achieves $2.85\times$ the training throughput of LASP and $1.50\times$ that of KCP. At $2\text{K}$ per NPU, the corresponding throughput ratios are $1.88\times$ and $1.25\times$, respectively.

\subsection{Temporary Memory}
\label{app:temporary_memory}

We profile one step after one warm-up step in a separate run. For each KDA scan, we subtract the allocation at entry from the peak allocation. Table~\ref{tab:app_mem} reports the maximum over ranks, layers, and both passes.

\begin{table}[H]
\centering
\caption{Peak temporary memory for the KDA scan (MB per NPU) at a sequence length of $2\text{K}$ per NPU.}
\label{tab:app_mem}
\small
\begin{tabular*}{.95\linewidth}{@{\extracolsep{\fill}}lrrrrrr@{}}
\toprule
& \multicolumn{6}{c}{Number of NPUs} \\
\cmidrule(lr){2-7}
Method & 8 & 16 & 32 & 64 & 128 & 256 \\
\midrule
LASP & 136.4 & 136.4 & 136.4 & 136.4 & 136.4 & 136.4 \\
KCP & 444.7 & 847.3 & 1,652.6 & 3,263.2 & 6,484.4 & 12,927.9 \\
KCP-P2P & 167.8 & 167.8 & 167.8 & 167.8 & 168.7 & 167.8 \\
\textbf{BFPS} & 142.6 & 143.2 & 142.8 & 142.8 & 143.7 & 143.3 \\
\bottomrule
\end{tabular*}
\end{table}

\clearpage
\setlength{\intextsep}{9pt plus 2pt minus 2pt}
\captionsetup[table]{skip=10pt}
\subsection{Ablation Study on KCP-P2P}
\label{app:ablation}

Replacing AllGather in KCP with recursive doubling reduces the KDA operator runtime (Table~\ref{tab:app_runtime}). As shown in Appendix~\ref{app:patterns}, BFPS and KCP-P2P require the same number of communication rounds. In a given scan round, a rank may send summaries for both halves of the sequence in KCP-P2P. With pairwise folding, each rank scans only one half in BFPS.

Table~\ref{tab:app_ptp} reports the speedup of BFPS over KCP-P2P based on the runtimes in Table~\ref{tab:app_runtime}. As the CP size increases from 8 to 256, the speedup grows from $1.04\times$ to $1.15\times$ at $16\text{K}$ per NPU and from $1.02\times$ to $1.07\times$ at $32\text{K}$ per NPU.

\begin{table}[H]
\centering
\caption{KDA operator speedup of BFPS over KCP-P2P by sequence length per NPU.}
\label{tab:app_ptp}
\small
\renewcommand{\arraystretch}{1.12}
\begin{tabular*}{.95\linewidth}{@{\extracolsep{\fill}}crrrrrr@{}}
\toprule
& \multicolumn{6}{c}{Number of NPUs} \\
\cmidrule(lr){2-7}
Length & 8 & 16 & 32 & 64 & 128 & 256 \\
\midrule
$16\text{K}$ & $1.04\times$ & $1.06\times$ & $1.09\times$ & $1.11\times$ & $1.13\times$ & $1.15\times$ \\
$32\text{K}$ & $1.02\times$ & $1.03\times$ & $1.04\times$ & $1.05\times$ & $1.06\times$ & $1.07\times$ \\
\bottomrule
\end{tabular*}
\end{table}

\subsection{Computation and Communication Overlap}
\label{app:overlap}

We evaluate the effect of overlapping computation and communication in BFPS using the same KDA configuration as in our 1B hybrid model. We vary the CP size from 8 to 256 at sequence lengths of $16\text{K}$ and $32\text{K}$ per NPU. Table~\ref{tab:app_overlap} compares the KDA operator runtime with and without the overlap schedule.

\begin{table}[H]
\centering
\caption{BFPS operator runtime (ms) without overlap and with both Stage~1 overlap and head-group pipelining.}
\label{tab:app_overlap}
\small
\renewcommand{\arraystretch}{1.12}
\begin{tabular*}{.95\linewidth}{@{\extracolsep{\fill}}clrrrrrr@{}}
\toprule
& & \multicolumn{6}{c}{Number of NPUs} \\
\cmidrule(lr){3-8}
Length & Schedule & 8 & 16 & 32 & 64 & 128 & 256 \\
\midrule
\multirow{2}{*}{$16\text{K}$} & w/o overlap & 34.00 & 34.64 & 35.20 & 36.04 & 36.45 & 37.00 \\
 & w/ overlap & 33.41 & 33.75 & 34.11 & 34.47 & 34.90 & 35.38 \\
\midrule
\multirow{2}{*}{$32\text{K}$} & w/o overlap & 65.12 & 65.39 & 66.07 & 66.56 & 67.33 & 67.83 \\
 & w/ overlap & 64.88 & 65.25 & 65.65 & 66.02 & 66.48 & 67.08 \\
\bottomrule
\end{tabular*}
\end{table}

Overlapping computation and communication reduces the KDA operator runtime at all CP sizes tested. On 256 NPUs, the relative reduction drops from $4.4\%$ to $1.1\%$ as the sequence length per NPU increases from $16\text{K}$ to $32\text{K}$. This is because, at a fixed CP size, longer sequences require more local computation without increasing the volume of data exchanged, so communication may account for a smaller fraction of the operator runtime. In future work, we plan to adapt the number of head groups to the sequence length per NPU and the CP size to better balance computation and communication.

\end{document}